\documentclass[10pt,twocolumn,letterpaper]{article}

\usepackage[pagenumbers]{cvpr} % To force page numbers, e.g. for an arXiv version

\usepackage[table]{xcolor}
\usepackage{booktabs, multirow, graphicx}

\definecolor{cvprblue}{rgb}{0.21,0.49,0.74}
\usepackage[pagebackref,breaklinks,colorlinks,allcolors=cvprblue]{hyperref}

\def\confName{CVPR}
\def\confYear{2027}

\title{Do Motion Representations Actually Capture Motion?}

\author{
Rajeev Goel$^{1}$\textsuperscript{*} \quad
Utkarsh Nath$^{1}$\textsuperscript{*} \quad
Utkrisht Nath$^{2}$ \\
Shrinu Kushagra$^{3}$ \quad
Pavan K. Turaga$^{1}$ \quad
Tejaswi Gowda$^{1}$ \\[4pt]
$^{1}$Arizona State University \quad
$^{2}$Stanford University \quad
$^{3}$University of Waterloo
}

\begin{document}
\twocolumn[{%
\renewcommand\twocolumn[1][]{#1}%
\maketitle
\begin{center}
    \centering
    \includegraphics[width=\linewidth]{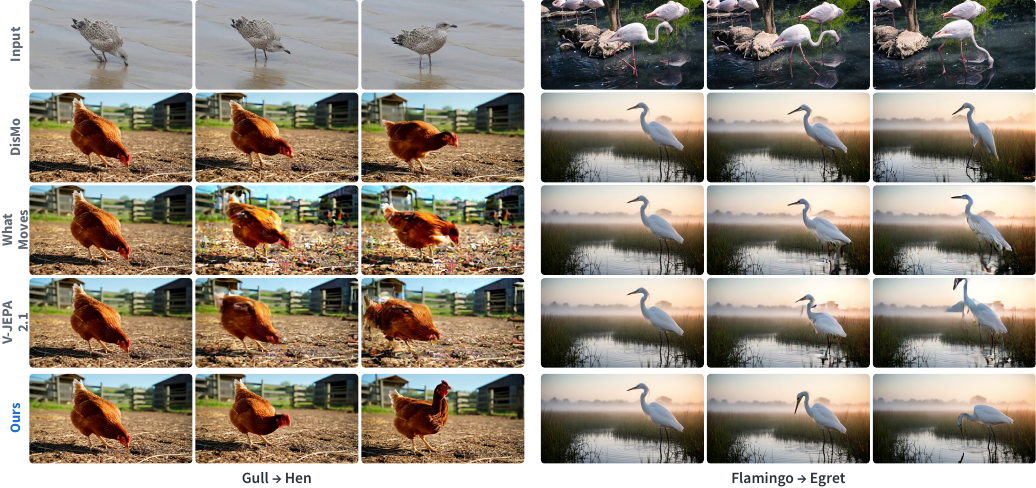}
    \captionof{figure}{\textbf{Illustration of cross-subject motion transfer generated by FreeMotion.} Existing methods (\text{DisMo}~\cite{dismo}, \text{What Moves}~\cite{whatmoves}, and \text{V-JEPA~2.1}~\cite{vjepa21}) often miss fine-grained articulations or distort subject and background appearance, while FreeMotion (\emph{Ours}) accurately captures source kinematics and preserves target visual fidelity.}
    \label{fig:teaser}
\end{center}
}]

\begingroup
  \renewcommand{\thefootnote}{\fnsymbol{footnote}}%
  \footnotetext[1]{Equal contribution. Correspondence to \texttt{rgoel15@asu.edu}.}%
\endgroup

\begin{abstract}
Motion transfer extracts a subject's movement from a source video and applies it to a new subject in a different scene. However, raw video captures \textit{apparent} motion, superimposing subject kinematics onto camera ego-motion and scene geometry. Existing methods derive driving signals directly from this apparent motion, either explicitly via pixel trajectories and optical flow, or implicitly through neural encoders trained with video-reconstruction objectives that incentivize memorizing camera and appearance cues. Consequently, existing methods fail to learn invariant motion representations, entangling kinematics with non-motion cues and generalizing poorly across novel subjects, viewpoints, and visual domains. To prevent this entanglement by design, we replace learned motion encoders with a parameter-free algebraic representation based on Spatial Semantic Pointers (SSPs). After subtracting estimated camera-induced optical flow to decompose video dynamics into foreground entities, camera motion, and background movement, we normalize sample coordinates within semantic body regions and bind local positions with displacements via circular convolution. These decoupled SSP streams are injected into a frozen video generator through spatially-routed low-rank adapters, preventing cross-subject leakage and enabling independent subject and camera control. Despite requiring zero learnable parameters in the motion encoder, FreeMotion is the only evaluated method to form cohesive, identity- and camera-invariant action clusters. Paired with Wan2.2-5B, FreeMotion sets a new state of the art in motion fidelity across DAVIS-30, MTBench-500, and MoveBench, reducing DAVIS-30 trajectory error by 45.1\% over DisMo while improving zero-shot cross-subject transfer direction accuracy by 40.6\% over DisMo and more than doubling transfer selectivity over What Moves. Project page: \url{https://freemotion-video.github.io/}.
\end{abstract}
\vspace{-4pt}    
\section{Introduction}
\label{sec:intro}

Humans effortlessly disentangle motion from appearance. Regardless of the camera viewpoint or the subject's identity, our visual system instantly extracts both \textit{where} motion occurs and \textit{what} that motion entails. While the spatial ``where'' can be easily grounded by drawing a segmentation mask, defining the kinematic ``what'' is notoriously difficult. Language offers only a coarse semantic proxy: a label such as ``jumping'' captures the high-level action category, but text fundamentally lacks the bandwidth to specify precise kinematics, such as the exact height, trajectory, or idiosyncratic style of the movement. Yet our visual system grasps these nuances effortlessly, reflecting a cognitive capacity to represent and reason about motion as an abstract, invariant phenomenon. Building a universal motion representation that replicates this capability remains a core challenge in video synthesis.

\begin{figure*}[t]
  \centering
  \includegraphics[width=\linewidth]{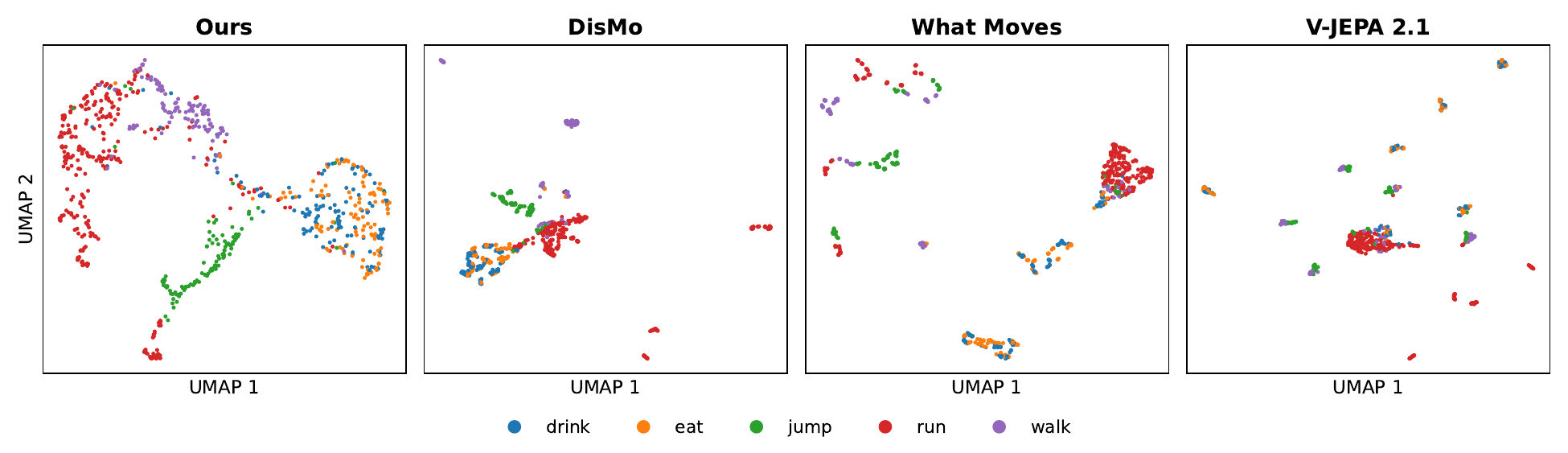}
\caption{\textbf{Action clustering (IARD + HMDB-51).} Joint UMAP projections of 500 clips from IARD and 260 in-the-wild movie clips from HMDB-51 across five action classes. FreeMotion (\emph{Ours}) forms cohesive, action-specific clusters across both datasets (overlapping only on kinematically similar upper-body actions \emph{eat} and \emph{drink}) and places related locomotion actions like \emph{walk} and \emph{run} in adjacent clusters. Conversely, learned encoders (DisMo~\cite{dismo}, What Moves~\cite{whatmoves}, and V-JEPA~2.1~\cite{vjepa21}) scatter IARD actions into fragmented islands while collapsing nearly all HMDB-51 clips into a single reddish dataset-specific clump. More visualizations in Appendix~\ref{app:umap}.}
  \label{fig:umap_intro}
\end{figure*}

Existing video synthesis methods attempt to replicate this ability by deriving driving signals directly from video, yet they fail to separate true kinematics from appearance, identity, and camera dynamics. Explicit approaches condition generation on raw optical flow or dense point tracks~\cite{motionprompting,wanmove,gwtf}, binding motion to rigid pixel coordinates rather than abstract, transferable actions. Conversely, recent state-of-the-art methods such as DisMo~\cite{dismo} and What Moves~\cite{whatmoves} train neural encoders end-to-end with an information bottleneck—conditioning a video generator on a static first frame for appearance while forcing a compressed latent code to reconstruct the target frames or trajectories. In practice, however, optimizing for raw video reconstruction creates an unavoidable shortcut. Raw pixel trajectories superimpose the subject's movement and shape onto camera ego-motion and scene geometry, allowing the encoder to satisfy the reconstruction loss simply by memorizing this entangled \textit{apparent} motion rather than isolating true kinematics. Ideally, the motion representation of an action like running should remain invariant, clustering tightly together regardless of the actor's identity or the camera's movement. As shown in Figure~\ref{fig:umap_intro}, however, none of the existing methods achieve this: even modern ``disentangled'' encoders scatter identical actions across fragmented, identity- and camera-dependent clusters. Consequently, while these methods perform well on curated, in-distribution examples where the source and target share similar camera and scene statistics, they fail to generalize reliably to out-of-distribution subjects, novel viewpoints, or arbitrary camera trajectories leading to distorted transferred action.

To structurally eliminate these shortcuts, we replace learned neural encoders with an explicit, parameter-free algebraic representation based on Spatial Semantic Pointers (SSPs)~\cite{komer2019, plate1995}. Drawn from Vector Symbolic Architectures, SSPs map continuous coordinates into high-dimensional vectors via phase encoding to construct compositional representations without trainable weights. While SSPs were originally formulated for static 2D spatial layouts~\cite{penzkofer25_aic}, we extend them to represent continuous kinematics by projecting part-normalized 2D positions and 2D displacements into high-dimensional spaces using independent phase bases, binding each displacement to its spatial origin via circular convolution, and summing them into a single vector. This operation collapses a variable-sized set of local motion vectors into a fixed-length descriptor encoding \textit{what} moves, \textit{where} it moves, and by \textit{how much}. Unlike naive spatial averaging, which washes out opposing limb movements, or learned pooling, which risks overfitting to training identities, algebraic superposition preserves fine-grained spatial structure with zero trainable parameters. Moreover, because circular convolution preserves exact position-displacement pairings while smoothly mapping similar trajectories to nearby points in vector space, identical actions naturally form compact, invariant clusters that generalize across unseen subjects, scales, and datasets (Figure~\ref{fig:umap_intro} and Appendix~\ref{app:umap}).

However, an algebraic encoding is only as disentangled as the motion field it receives: feeding raw optical flow into an SSP would still bind camera-induced displacement to the subject. To isolate pure subject kinematics, we pair our SSP representation with a geometry-aware decomposition pipeline that separates observed optical flow into three distinct streams-foreground entities, camera ego-motion, and background dynamics, by subtracting estimated camera-induced flow prior to encoding. Each tracked entity is partitioned into semantic body regions, normalized by part and body scale, and encoded into a compact kinematic SSP vector. We then inject these decoupled entity, camera, and background SSP streams into a frozen image-to-video generator via conditional low-rank adapters, spatially routing each token strictly to the video patches it overlaps. This structural separation eliminates cross-subject leakage and grants independent control over subject and camera dynamics. Despite requiring zero learnable parameters in the motion encoder, our representation is the only evaluated method that forms cohesive, identity- and camera-invariant action clusters (Fig.~\ref{fig:umap_intro}). FreeMotion achieves a new state of the art in motion fidelity across DAVIS-30, MTBench-500, and MoveBench while cutting DAVIS-30 trajectory error by 45.1\% over DisMo, and delivers superior zero-shot cross-subject transfer, boosting direction accuracy by 40.6\% over DisMo and more than doubling transfer selectivity over What Moves. 

\begin{itemize}
    \item \textbf{Evaluating Invariance in Motion Representations:} We empirically demonstrate that existing motion representations fail to isolate pure action kinematics across viewpoints, domains, and camera perturbations. As shown in Fig.~\ref{fig:umap_intro}, FreeMotion is the only evaluated method that forms cohesive, identity- and camera-invariant action clusters.

    \item \textbf{Algebraic Motion Disentanglement via Kinematic SSPs:} We introduce a parameter-free motion representation that extends Spatial Semantic Pointers to the spatio-temporal domain using independent phase bases, binding part-normalized positions with local displacements to capture invariant kinematics free of appearance and domain shortcuts.
    \item \textbf{Decoupled, Spatially-Routed Conditioning:} We pair kinematic SSPs with geometry-aware flow decomposition, separating entity, camera, and background motion prior to encoding and injecting each stream into a frozen video generator via spatially-routed low-rank adapters to prevent cross-subject leakage and enable independent subject and camera control.
    \item \textbf{State-of-the-Art Fidelity and Transfer Selectivity:} Across DAVIS-30, MTBench-500, and MoveBench, our zero-parameter encoder outperforms ten training-free, fine-tuning, and learned baselines, cutting DAVIS-30 trajectory error by 45.1\% over DisMo, preserving invariance under camera perturbations (0.87 vs.\ 0.50 cosine similarity), and improving cross-subject transfer direction accuracy and selectivity by 40.6\% and 107.1\% over DisMo and What Moves, respectively.
\end{itemize}

\section{Related Work}
\label{sec:related_work}

\noindent\textbf{Motion Representations in Motion Transfer.}
Transferring motion from a reference video to a new subject requires a representation that isolates physical kinematics from source appearance, spatial layout, and camera dynamics. Existing approaches toward this goal fall into three broad families. The first extracts or fits a clip-specific representation inside a text-to-video generator at test time. Training-free methods invert a source video and guide sampling via internal space-time diffusion features~\cite{dmt}, attention maps~\cite{ditflow, halo}, or predicted clean latents~\cite{flowmotion}, while ConMo~\cite{gao2025conmocontrollablemotiondisentanglement} masks multi-subject guidance. Per-video fine-tuning methods store motion in low-rank adapters~\cite{lora} fit to each source clip: MotionDirector~\cite{motiondirector} trains dual spatial-temporal LoRAs with an appearance-debiased loss, Follow-Your-Motion~\cite{ma2025follow} uses decoupled spatial-temporal attention tuning, and DeT~\cite{det} aligns diffusion attention with trajectory losses. Because both approaches operate on text-to-video pipelines, they require costly test-time optimization, cannot animate a target initial frame, and entangle subject and camera motion. The second family drives image-to-video generators~\cite{ltxvideo, wan2025} with explicit pixel signals such as dense point tracks~\cite{motionprompting, wanmove, cotracker3}, flow-warped noise~\cite{gwtf}, or layered 3D point and camera renderings~\cite{chen2025perception, lee2026generative}. Tied to source pixel coordinates, these signals carry camera parallax into the target scene and transfer poorly across differing scales or shapes without category-specific 3D body models~\cite{lee2026generative}. The third family trains a reusable encoder once: DisMo~\cite{dismo} learns frame-level embeddings via frame prediction and conditional LoRAdapters~\cite{stracke2024}, What Moves~\cite{whatmoves} predicts regional point tracks, V-JEPA~2.1~\cite{vjepa21} learns dense masked video features, and vision-language-action models quantize frame transitions into latent actions~\cite{lapa, univla, villax}. Because their training targets superimpose subject and camera motion, these encoders satisfy reconstruction by memorizing apparent motion, causing identical actions to fracture by viewpoint and dataset domain (Sec.~\ref{sec:representation_analysis}), while global frame codes~\cite{dismo} leak motion across subjects. FreeMotion avoids test-time tuning and encoder shortcuts by subtracting camera-induced flow before encoding, normalizing kinematics within category-agnostic semantic regions~\cite{dinov3, sam3}, and spatially routing algebraic tokens strictly to their corresponding patches.

\noindent\textbf{Algebraic Representations.}
Aggregating a variable number of position-displacement pairs into a fixed-width vector without trainable pooling requires a structured algebraic framework. Vector Symbolic Architectures, specifically Holographic Reduced Representations~\cite{plate1995}, bind distributed representations in high-dimensional space via circular convolution. Komer et al.~\cite{komer2019} extended this formalism to continuous domains with Spatial Semantic Pointers (SSPs), recently used for static 2D image layouts~\cite{penzkofer25_aic}. We extend SSPs to spatio-temporal video kinematics: FreeMotion binds region-normalized coordinates with camera-compensated displacements~\cite{searaft, da3} via confidence-weighted, unit-normalized superposition, achieving parameter-free invariance to subject scale, frame position, and camera ego-motion.
\section{Method}
\label{sec:method}

\begin{figure*}[t]
    \centering
    \includegraphics[width=\textwidth]{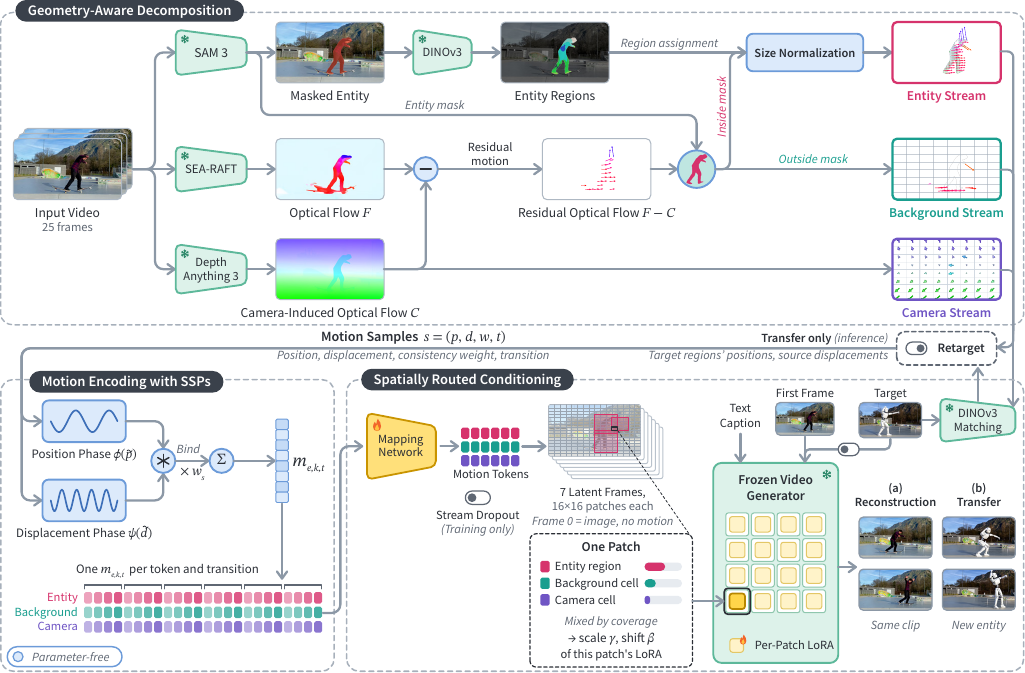}
    \caption{\textbf{FreeMotion pipeline.} \textbf{(Top) Geometry-Aware Decomposition:} We subtract depth-reprojected camera flow $C$ from observed optical flow to isolate residual motion, and partition samples into size-normalized entity regions, background cells, and camera cells. \textbf{(Bottom Left) Motion Encoding:} Positions and displacements are bound algebraically via circular convolution ($\circledast$) of Spatial Semantic Pointers (SSPs) and summed with confidence weights into parameter-free vectors. \textbf{(Bottom Right) Spatially Routed Conditioning:} A mapping network projects SSPs into motion tokens that modulate a frozen video generator via per-patch LoRAdapters weighted by fractional patch coverage, enabling both \textbf{(a)} reconstruction and \textbf{(b)} zero-shot motion transfer.}
    \label{fig:pipeline}
\end{figure*}

\subsection{Overview}
\label{sec:overview}

Given a source video $V = \{I_0, \dots, I_T\}$, a target initial frame $I'_0$, and a text prompt, our goal is to animate $I'_0$ so that the target subject performs the source subject's motion, while transferring source camera movement only when desired and never leaking source appearance. Rather than training a motion encoder on raw video, we extract camera-compensated motion directly from the source video, encode it through a fixed, parameter-free algebraic representation, and train only lightweight conditioning adapters on top of a frozen image-to-video generator.

FreeMotion operates in three stages (Fig.~\ref{fig:pipeline}). First, we decompose the optical flow of the source video into three streams: foreground entities, camera motion, and residual background motion. We partition each tracked entity into semantic body regions and divide the camera and background fields into uniform spatial grids (Sec.~\ref{sec:decomposition}). Second, at each time step, we encode the motion samples within each entity region and grid cell into a fixed-length, parameter-free Spatial Semantic Pointer (SSP) (Sec.~\ref{sec:ssp}). Third, we condition the frozen generator (which takes $I'_0$ and the text prompt) on these SSP vectors via trainable conditional low-rank adapters (LoRAdapters), routing each vector strictly to the video patches covered by its region or grid cell (Sec.~\ref{sec:conditioning}).

This design separates how an entity moves from where it appears and how large it is in the frame. Because sample positions are normalized within each region and displacements are scaled by the entity's overall size, the SSP vectors encode only relative part motion and contain no information about the entity's frame coordinates or scale. Instead, spatial placement is handled during conditioning: each region's vector is routed only to the video patches covered by that region in the frame. Consequently, the same motion vectors can drive a target subject at a different location or scale simply by routing them to the target subject's patches, while the camera and background streams can be kept, replaced, or omitted independently.

\subsection{Geometry-Aware Decomposition}
\label{sec:decomposition}
The apparent motion in a video combines the physical movement of individual entities, the camera's motion, and the movement of other scene elements, such as water or foliage. FreeMotion separates these components prior to encoding so that each is described by its own stream.

\noindent\textbf{Entities and semantic regions.}
Given video frames $I_0, \dots, I_T$, we segment and track foreground entities using SAM~3~\cite{sam3} to obtain binary masks $M_e^t$ for each entity $e \in \{1, \dots, E\}$. Because articulated body parts move independently and cross-category transfer requires matching corresponding anatomical structures, encoding an entire entity as a single region would average out part-level kinematics. We therefore partition each entity mask $M_e^t$ into $N_{\text{reg}}$ semantic regions by clustering dense DINOv3 features~\cite{dinov3}. Because these features capture functional structure rather than surface texture, corresponding anatomical parts across categories (e.g., human and quadruped limbs) map to the same region index $k \in \{1, \dots, N_{\text{reg}}\}$.

\noindent\textbf{Camera and residual motion.}
Observed optical flow captures apparent pixel displacement rather than true scene motion: when a camera tracks a moving subject, the subject can appear stationary in the frame while the static background moves past. Encoding observed flow directly would therefore entangle subject kinematics with camera ego-motion. To separate the two between consecutive frames $I_t$ and $I_{t+1}$, we estimate observed optical flow $F_t$ with SEA-RAFT~\cite{searaft} and camera-induced flow $C_t$ with Depth Anything~3~\cite{da3}, where $C_t(x)$ denotes the apparent displacement at pixel $x$ caused purely by camera movement. Subtracting $C_t$ from $F_t$ removes camera parallax: the residual flow $F_t - C_t$ vanishes on rigid static structures and isolates the physical movement of foreground entities and non-rigid background elements.

\noindent\textbf{Motion samples.}
At each time step $t$, we discretize the separated flow fields on a uniform pixel grid into motion samples $s = (p_s, d_s, w_s, t)$, pairing a 2D position $p_s$ with a 2D displacement $d_s$ and a forward-backward flow consistency weight $w_s \in [0, 1]$ to suppress unreliable flow at occlusions and motion boundaries. Samples inside each entity mask $M_e^t$ form the entity stream and are assigned to the region set $S_{e,k,t}$ matching the quantized DINOv3 feature at $p_s$ with residual displacement $d_s = F_t(p_s) - C_t(p_s)$. Samples outside all entity masks form the background stream (also driven by $F_t - C_t$), while the camera stream samples pure camera-induced flow $d_s = C_t(p_s)$; both the background and camera streams are partitioned into fixed spatial frame grids.

\noindent\textbf{Sample normalization.}
To make an entity's motion representation invariant to its global frame position and scale, we normalize each entity sample $s \in S_{e,k,t}$ into a canonical, region-centric coordinate system prior to encoding:
{\abovedisplayskip=4pt \belowdisplayskip=4pt
\begin{equation}
  \tilde{p}_s = \frac{p_s - o_{e,k,t}}{\sqrt{a_{e,k,t}}}, \qquad \tilde{d}_s = \frac{d_s}{\sqrt{a_{e,t}}},
  \label{eq:normalization}
\end{equation}
}
where $o_{e,k,t}$ is the bounding-box origin of region $k$, and $a_{e,k,t}$ and $a_{e,t}$ denote the pixel areas of region $k$ and the full entity mask $M_e^t$, respectively. Normalizing offsets by the regional scale $\sqrt{a_{e,k,t}}$ maps each body part onto a standardized domain regardless of physical size, whereas scaling displacements by the full entity size $\sqrt{a_{e,t}}$ preserves relative part velocities with respect to the subject's overall body dimensions. Because the camera and background streams capture global frame dynamics, their samples retain image-space coordinates.

\subsection{Motion Encoding with SSPs}
\label{sec:ssp}

Following the decomposition in Sec.~\ref{sec:decomposition}, the number of motion samples within each entity region and grid cell varies across frames as subjects move and deform. Simply averaging regional displacements would discard their internal spatial structure, whereas pooling them with a trainable network risks reintroducing appearance shortcuts. We therefore require a parameter-free encoding that maps a variable-sized set of position-displacement pairs into a fixed-length vector, preserves the exact pairing between each displacement and its spatial origin, and maps similar motion patterns to nearby vectors.

\noindent\textbf{Continuous encoding of positions and displacements.}
We construct this representation using Spatial Semantic Pointers (SSPs)~\cite{komer2019}, which project continuous coordinates into a $D$-dimensional space via the phases of a fixed multi-scale, multi-orientation frequency bank. For a normalized position $\tilde{p}_s \in \mathbb{R}^2$ and displacement $\tilde{d}_s \in \mathbb{R}^2$, we define their real-valued continuous encodings $\phi(\tilde{p}_s), \psi(\tilde{d}_s) \in \mathbb{R}^D$ as
\begin{equation}
\small
\phi(\tilde{p}_s) = \mathcal{F}^{-1}[\exp(iA\tilde{p}_s)], \;\; \psi(\tilde{d}_s) = \mathcal{F}^{-1}[\exp(iB\tilde{d}_s)],
\label{eq:ssp_pos_disp}
\end{equation}
where $A, B \in \mathbb{R}^{D \times 2}$ are independently sampled conjugate-symmetric phase matrices and $\mathcal{F}^{-1}$ is the inverse discrete Fourier transform. Because the inner product between two SSPs decays smoothly with the Euclidean distance between their coordinates, nearby positions and similar displacements map to highly similar vectors. To bind each displacement to its spatial origin, we combine $\phi(\tilde{p}_s)$ and $\psi(\tilde{d}_s)$ via circular convolution ($\circledast$), which adds their phases in the frequency domain~\cite{plate1995}:
\begin{equation}
  \phi(\tilde{p}_s) \circledast \psi(\tilde{d}_s) = \mathcal{F}^{-1}\!\left[\exp\!\big(i (A \tilde{p}_s + B \tilde{d}_s)\big)\right].
  \label{eq:ssp_binding}
\end{equation}
Using independent phase matrices $A$ and $B$ is essential: if $A = B$, circular convolution reduces to coordinate addition, $\phi(\tilde{p}_s) \circledast \phi(\tilde{d}_s) = \phi(\tilde{p}_s + \tilde{d}_s)$, retaining only the trajectory endpoint and losing the origin-displacement pairing.

\noindent\textbf{Region and cell vectors.}
For each semantic region $k$ of entity $e$ at time step $t$, we aggregate the bound sample vectors into a single unit-normalized vector via confidence-weighted superposition:
\begin{equation}
  m_{e,k,t} = \frac{\sum_{s \in S_{e,k,t}} w_s \left(\phi(\tilde{p}_s) \circledast \psi(\tilde{d}_s)\right)}{\left\lVert \sum_{s \in S_{e,k,t}} w_s \left(\phi(\tilde{p}_s) \circledast \psi(\tilde{d}_s)\right) \right\rVert_2}.
  \label{eq:region_vector}
\end{equation}
Because the sum is normalized to unit length, the weights $w_s$ govern only the relative contribution of samples within a region, allowing reliable displacements to dominate while still representing regions with lower-confidence flow. Empty or occluded regions ($S_{e,k,t}=\emptyset$) are set to $m_{e,k,t}=\mathbf{0}$. Camera and background streams are encoded identically over the samples within each of their spatial grid cells. This algebraic encoding requires no trainable parameters, maintains a fixed dimension $D$ regardless of sample count, and, paired with its region index $k$, explicitly represents what moves, where, and by how much.

\subsection{Spatially Routed Conditioning}
\label{sec:conditioning}

We condition a frozen image-to-video generator via conditional low-rank adapters (LoRAdapters)~\cite{lora, stracke2024}, modulating the attention and feed-forward projections of each transformer block with a per-patch conditioning vector. Because each latent frame of the generator spans four consecutive frame transitions, a lightweight mapping network concatenates the four corresponding SSP vectors in temporal order and projects them into a single compact motion token, preserving motion that reverses direction within a latent window and yielding one token per entity region and one per camera and background grid cell.

\noindent\textbf{Patch-level modulation.}
To localize motion control, each motion token modulates only the video patches that spatially overlap its corresponding region or grid cell. Specifically, the routing weight between a motion token and a video patch is given by the fraction of the patch covered by that region's bounding box or grid cell, averaged across the latent window. At each patch, the weights of overlapping tokens are normalized to sum to one, and the patch's conditioning vector is computed as the weighted sum of those tokens. Patches with no overlapping tokens, as well as the initial latent frame, receive no modulation.

\noindent\textbf{Stream dropout and motion transfer.}
During training, we randomly drop individual streams (entity, camera, or background) or all streams jointly, leaving unconditioned patches to the generator's prior. This enables any subset of streams to be supplied or omitted at inference time and supports classifier-free guidance on the motion condition. At test time, transferring motion from a source subject to a target subject in $I'_0$ requires no optimization: we segment the target subject in $I'_0$, partition it into semantic regions $k \in \{1,\dots,N_{\text{reg}}\}$, and re-bind each source region's normalized displacements $\tilde{d}_s$ to the corresponding target region's canonical coordinates $\tilde{p}_{s'}$. For future frames ($t > 0$), target region bounding boxes are advected forward by integrating the scale-adjusted source displacements and camera flow $C_t$, routing each motion token to the moving target patches across the sequence.

% \textbf{Stream dropout and motion transfer.}
% During training, we apply independent stream dropout by randomly masking the motion tokens of the entity, camera, or background streams. This forces the generator to synthesize plausible dynamics whenever a stream is omitted, enabling any subset of streams to be supplied or left unspecified at inference time. At test time, transferring motion from a source subject to a target subject in a new initial frame requires no test-time optimization: we extract the semantic regions $k \in \{1, \dots, N_{\text{reg}}\}$ of the target subject from the initial frame, match each region to its corresponding source region SSP vector $m_{e_{\text{src}}, k, t}$, and route the resulting motion tokens to the target subject's patches across the generated sequence.

\section{Experiments}
\label{sec:experiments}

% We evaluate FreeMotion on both the intrinsic quality of its motion representation and its effectiveness for conditioning frozen video generators. After detailing our implementation and training setup (Sec.~\ref{sec:implementation}), we directly probe the representation space to evaluate action clustering, identity invariance, and out-of-distribution generalization prior to video generation (Sec.~\ref{sec:representation_analysis}). We then compare FreeMotion against training-free, per-video fine-tuning, and learned conditioning baselines across three standard benchmarks (Sec.~\ref{sec:sota}), evaluate cross-subject motion transfer (Sec.~\ref{sec:transfer}), and ablate the three motion streams and semantic region decomposition (Sec.~\ref{sec:ablation}).

\noindent\textbf{Implementation details.}
For decomposition and encoding, we quantize DINOv3 features (via top-3 PCA) into $N_{\text{reg}} = 12$ entity regions, partition camera and background streams into $4 \times 4$ and $8 \times 8$ spatial grids, prune flow samples with consistency $w_s < 10^{-3}$, and set the SSP frequency bank to $n_s = n_r = 32$ scales and rotations ($D = 6 n_s n_r + 1 = 6145$). We attach FreeMotion to two frozen image-to-video generators, LTX-Video-2B~\cite{ltxvideo} and Wan2.2-TI2V-5B~\cite{wan2025}, via rank-64 conditional LoRAdapters in the attention and feed-forward projections. Both adapters are trained on 764k clips (25 frames at $512 \times 512$) compiled from Kinetics-700~\cite{kinetics700}, OpenVid-1M~\cite{openvid}, and SA-V~\cite{sam2} with precomputed motion samples. We train with AdamW~\cite{adamw} (learning rate $10^{-4}$, batch size 128) for 60k steps, applying dropout of 0.1 to captions, 0.1 independently to each motion stream, and 0.05 to all streams jointly. Inference uses 50 sampling steps with text and motion guidance scales of 3 (full details in Appendix~\ref{app:implementation}).

\subsection{Properties of the Motion Representation}
\label{sec:representation_analysis}

Before evaluating video generation, we examine whether existing encoders and FreeMotion isolate action kinematics from actor identity, camera viewpoint, and dataset domain.We evaluate on 500 controlled multi-view clips from IARD~\cite{dismo} and 260 in-the-wild movie clips from HMDB-51~\cite{kuehne2011hmdb} across five actions (\emph{drink}, \emph{eat}, \emph{jump}, \emph{run}, and \emph{walk}). We compare FreeMotion against DisMo~\cite{dismo}, What Moves~\cite{whatmoves}, V-JEPA~2.1~\cite{vjepa21}, and three latent action models (LAPA~\cite{lapa}, UniVLA~\cite{univla}, and villa-X~\cite{villax}) using UMAP visualizations (Figure~\ref{fig:umap_intro} and Appendix~\ref{app:umap}).

In the UMAP projections (Figure~\ref{fig:umap_intro} and Appendix~\ref{app:umap}), learned baselines fail to group clips of the same action into unified clusters or reflect kinematic similarity across actions. On IARD, DisMo splits \emph{walk} into four disconnected islands and scatters \emph{run} into five sub-clusters polarized by actor identity (its largest \emph{walk} island almost entirely excludes \emph{Giuliano}, and several peripheral \emph{run} islands contain only one or two actors). What Moves similarly fragments \emph{walk}, \emph{run}, and \emph{jump} into nearly ten mixed streaks, V-JEPA~2.1 organizes the space by the five camera viewpoints rather than action, and the latent action models (LAPA, UniVLA, and villa-X) mix full-body IARD actions into an unstructured mass. Under joint projection with HMDB-51, all six learned baselines collapse the in-the-wild movie clips into a single reddish dataset-specific clump regardless of action.

Conversely, by removing camera-induced flow and normalizing coordinates within semantic body regions prior to encoding, FreeMotion organizes the embedding space strictly by action kinematics: clips of the same action across both datasets merge into cohesive, action-specific clusters that mix actor identities uniformly, while kinematically related actions (e.g., \emph{walk} and \emph{run}) sit closer together than distinct ones. Under synthetic camera pans (Appendix~\ref{app:camera_perturbation}), FreeMotion also eliminates net camera-induced representation drift.

\subsection{Comparison with the State of the Art}
\label{sec:sota}

We evaluate downstream video generation on three standard benchmarks: DAVIS-30~\cite{motionprompting} (30 clips from DAVIS~\cite{davis}) and MoveBench~\cite{wanmove} (1,018 clips), where each video is reconstructed from its first frame and its own motion, and MTBench-500~\cite{det}, which pairs 100 source videos with five text prompts each. Across all three benchmarks, we measure motion fidelity using tracklet-based Motion Fidelity (MF)~\cite{dmt} and Harmonic Motion Fidelity (HMF)~\cite{det}. On DAVIS-30 and MoveBench, we also report PSNR, LPIPS, FVD, and end-point error (EPE) against ground-truth optical flow (DAVIS-30) or annotated point tracks (MoveBench), while on MTBench-500 we report text-video CLIP similarity as Edit Fidelity (EF). We compare against ten baselines spanning three families: training-free text-to-video methods (DMT~\cite{dmt}, DiTFlow~\cite{ditflow}, HALO~\cite{halo}, and FlowMotion~\cite{flowmotion}), per-video text-to-video fine-tuning methods (MotionDirector~\cite{motiondirector} and Follow-Your-Motion~\cite{ma2025follow}), and image-to-video conditioning methods trained from scratch on our corpus using the exact same frozen backbones as FreeMotion (DisMo~\cite{dismo} on both backbones, plus What Moves~\cite{whatmoves} using released motion encoders, Motion Prompting~\cite{motionprompting} using CoTracker3~\cite{cotracker3} tracks, and a self-supervised V-JEPA~2.1~\cite{vjepa21} encoder trained on our data on LTX-Video-2B). FreeMotion and all baselines trained on our corpus generate 25 frames at $512 \times 512$ resolution, whereas the remaining methods are evaluated at their native resolution and frame count.

As shown in Table~\ref{tab:sota}, FreeMotion with Wan2.2-5B achieves state-of-the-art performance across all three benchmarks, reaching 0.913 HMF on DAVIS-30, 0.915 on MTBench-500, and 0.922 on MoveBench, while securing the best PSNR, LPIPS, FVD, and EPE on DAVIS-30 and MoveBench. On MTBench-500 and MoveBench, FreeMotion with LTX-Video-2B ranks second overall in motion fidelity, surpassed only by our Wan2.2-5B model. In a controlled comparison against DisMo using identical generator backbones, training data, and LoRAdapter architectures, FreeMotion increases HMF by up to 6.9\% and MF by up to 12.8\% across benchmarks, while improving all reconstruction metrics on Wan2.2-5B, including a 45.1\% reduction in DAVIS-30 EPE and a 10.3\% reduction in MoveBench FVD. FreeMotion likewise outperforms What Moves, Motion Prompting, and V-JEPA~2.1 across all metrics, and surpasses all training-free and per-video fine-tuning methods without test-time optimization. Qualitative comparisons and component ablations are provided in Figure~\ref{fig:teaser} and Appendices~\ref{app:ablation} and~\ref{app:qualitative}.

\begin{table*}[t]
\centering
\caption{\textbf{Comparison with the state of the art.} We compare with ten motion transfer methods, grouped into training-free methods, per-video fine-tuning, and methods trained on our data, with respect to motion fidelity, reconstruction quality, and text adherence on DAVIS-30, MTBench-500, and MoveBench. With Wan2.2, FreeMotion achieves the best motion fidelity on all three benchmarks and the best reconstruction quality on DAVIS-30 and MoveBench, and with either backbone it exceeds every baseline trained on the same data in motion fidelity. Text-driven methods obtain higher edit fidelity (EF) on MTBench because they generate the prompted subject instead of starting from the source frame. }
\label{tab:sota}
\setlength{\tabcolsep}{3pt}
\resizebox{\textwidth}{!}{%
\begin{tabular}{llcccccccccccccc}
\toprule
 & & \multicolumn{6}{c}{DAVIS-30} & \multicolumn{3}{c}{MTBench-500} & \multicolumn{5}{c}{MoveBench} \\
\cmidrule(lr){3-8} \cmidrule(lr){9-11} \cmidrule(lr){12-16}
Method & Backbone & HMF $\uparrow$ & MF $\uparrow$ & PSNR $\uparrow$ & LPIPS $\downarrow$ & FVD $\downarrow$ & EPE $\downarrow$ & HMF $\uparrow$ & MF $\uparrow$ & EF $\uparrow$ & HMF $\uparrow$ & PSNR $\uparrow$ & LPIPS $\downarrow$ & FVD $\downarrow$ & EPE $\downarrow$ \\
\midrule
\multicolumn{16}{l}{\textit{Training-free}} \\
DMT~\cite{dmt} & ZeroScope & \underline{.879} & \underline{.898} & 14.90 & .592 & 1923 & 5.01 & .875 & .878 & 30.58 & .844 & 15.57 & .543 & 291 & 11.3 \\
DiTFlow~\cite{ditflow} & CogVideoX-5B & .805 & .736 & 11.47 & .695 & 2437 & 10.62 & .787 & .728 & \textbf{31.53} & .780 & 12.09 & .607 & 398 & 15.4 \\
HALO~\cite{halo} & CogVideoX-5B & .755 & .672 & 13.04 & .694 & 2416 & 11.54 & .737 & .646 & 31.07 & .702 & 14.76 & .551 & 332 & 16.9 \\
FlowMotion~\cite{flowmotion} & Wan2.1-1.3B & .735 & .685 & 15.62 & .581 & 1812 & 9.96 & .738 & .669 & 30.26 & .748 & 16.50 & .503 & 289 & 16.4 \\
\midrule
\multicolumn{16}{l}{\textit{Per-video fine-tuning}} \\
MotionDirector~\cite{motiondirector} & ZeroScope & .853 & .808 & 14.71 & .655 & 2453 & 6.61 & .855 & .814 & 30.02 & .861 & 16.53 & .520 & 346 & 9.1 \\
Follow-Your-Motion~\cite{ma2025follow} & Wan2.1-1.3B & .771 & .706 & 12.56 & .649 & 2386 & 11.51 & .733 & .615 & \underline{31.47} & .776 & 13.65 & .510 & 275 & 13.0 \\
\midrule
\multicolumn{16}{l}{\textit{Trained on our data}} \\
Motion Prompting~\cite{motionprompting} & LTX-Video-2B & .712 & .526 & 12.96 & .615 & 2960 & 7.67 & .855 & .817 & 25.51 & .854 & 21.70 & .251 & 60 & 7.4 \\
What Moves~\cite{whatmoves} & LTX-Video-2B & .808 & .723 & 13.63 & .576 & 2287 & 5.75 & .868 & .798 & 25.30 & .892 & 20.32 & .362 & 224 & 5.3 \\
V-JEPA 2.1~\cite{vjepa21} & LTX-Video-2B & .792 & .704 & 12.56 & .633 & 3041 & 6.66 & .851 & .787 & 25.05 & .881 & 19.49 & .369 & 188 & 10.9 \\
DisMo~\cite{dismo} & LTX-Video-2B & .837 & .800 & 15.91 & .482 & 1682 & 4.49 & .864 & .814 & 25.60 & .884 & 23.09 & .233 & 49 & 4.9 \\
DisMo~\cite{dismo} & Wan2.2-5B & .865 & .854 & \underline{18.06} & \underline{.349} & \underline{771} & \underline{3.68} & .858 & .818 & 25.36 & .863 & \underline{23.31} & \underline{.197} & \underline{39} & \underline{4.6} \\
\midrule
\multicolumn{16}{l}{\textit{Ours}} \\
\rowcolor{gray!12} FreeMotion & LTX-Video-2B & .868 & .863 & 15.86 & .473 & 1644 & 4.08 & \underline{.897} & \underline{.882} & 25.62 & \underline{.913} & 23.06 & .227 & 51 & 6.2 \\
\rowcolor{gray!12} FreeMotion & Wan2.2-5B & \textbf{.913} & \textbf{.920} & \textbf{19.13} & \textbf{.310} & \textbf{767} & \textbf{2.02} & \textbf{.915} & \textbf{.923} & 25.35 & \textbf{.922} & \textbf{24.08} & \textbf{.179} & \textbf{35} & \textbf{4.1} \\
\bottomrule
\end{tabular}}
\end{table*}

\begin{table*}[t]
\centering
\caption{\textbf{Motion transfer.} We transfer the motion of a source subject, together with the camera motion of the source video, to the subject of a target image on 85 MTBench pairs. FreeMotion achieves the best direction, speed, camera-compensated fidelity, and selectivity. Selectivity is the fidelity on the target subject minus the fidelity outside it. The subscript cam denotes that camera motion is removed from both videos.}
\label{tab:transfer}
\small
\setlength{\tabcolsep}{4pt}
\begin{tabular}{llccccccc}
\toprule
Method & Backbone & Dir. $\uparrow$ & Speed $\rightarrow$1 & Fid. $\uparrow$ & Fid.\textsubscript{cam} $\uparrow$ & Sel.\textsubscript{cam} $\uparrow$ & Cam.\ err. $\downarrow$ & CLIP-I $\uparrow$ \\
\midrule
DisMo~\cite{dismo} & LTX-Video-2B & .491 & .62 & .626 & .572 & .392 & 1.94 & .853 \\
What Moves~\cite{whatmoves} & LTX-Video-2B & .397 & .51 & \textbf{.749} & .408 & .239 & 4.67 & .796 \\
Motion Prompting~\cite{motionprompting} & LTX-Video-2B & .429 & .72 & .550 & .499 & .343 & \textbf{1.54} & .834 \\
V-JEPA 2.1~\cite{vjepa21} & LTX-Video-2B & .325 & .36 & .683 & .359 & .183 & 5.22 & .791 \\
DisMo~\cite{dismo} & Wan2.2-5B & .485 & .57 & .591 & .619 & .439 & 2.22 & \textbf{.905} \\
\midrule
\rowcolor{gray!12} FreeMotion & LTX-Video-2B & \underline{.648} & \underline{.76} & .705 & \underline{.675} & \underline{.495} & \underline{1.66} & .849 \\
\rowcolor{gray!12} FreeMotion & Wan2.2-5B & \textbf{.682} & \textbf{.90} & \underline{.744} & \textbf{.714} & \textbf{.536} & 1.91 & \underline{.895} \\
\bottomrule
\end{tabular}
\end{table*}

\subsection{Motion Transfer}
\label{sec:transfer}

We evaluate cross-subject motion transfer on 85 video pairs from MTBench~\cite{det}, matching the most moving subject of a source video with the largest subject of a target video. Given the target first frame and caption, each method transfers the source subject's motion alongside the source camera trajectory; FreeMotion achieves this without test-time optimization by binding the source subject's normalized displacements directly to the target subject's canonical region positions. We compare against the image-to-video baselines trained on our corpus, as text-to-video pipelines cannot condition on a target frame. Using CoTracker3~\cite{cotracker3} tracks, we measure camera-compensated, scale-normalized \emph{Direction} (cosine similarity) and \emph{Speed} (magnitude ratio) against the source subject, tracklet motion \emph{Fidelity}~\cite{dmt} on the target subject, \emph{Leakage} onto remaining scene subjects, and \emph{Selectivity}~\cite{whatmoves} (Fidelity minus Leakage), reported both with and without camera motion ($\text{Fid.}_{\text{cam}}$ and $\text{Sel.}_{\text{cam}}$), alongside per-frame camera EPE (\emph{Camera error}) and frame-to-target \emph{CLIP-I}.

As shown in Table~\ref{tab:transfer}, FreeMotion with Wan2.2-5B achieves the best direction accuracy, speed ratio, camera-compensated fidelity, and selectivity, while FreeMotion with LTX-Video-2B achieves the lowest camera error among the video encoder baselines (DisMo, What Moves, and V-JEPA~2.1), second only to trajectory-conditioned Motion Prompting. In a controlled comparison with DisMo on identical backbones, spatially routing region tokens strictly to the target subject's patches rather than modulating the entire frame reduces cross-subject interference and boosts camera-compensated selectivity ($\text{Sel.}_{\text{cam}}$) by 26.3\% on LTX-Video-2B and 22.1\% on Wan2.2-5B. Compared against the localized representations of What Moves, explicitly decomposing and transferring camera motion rather than absorbing it into subject tracks increases direction accuracy by 63.2\%, camera-compensated fidelity by 65.4\%, and camera-compensated selectivity by 107.1\%, alongside a 64.5\% reduction in camera error, with qualitative examples in Figure~\ref{fig:teaser} and Appendix~\ref{app:qualitative}.

\vspace{-2pt}
\section{Conclusion}
\label{sec:conclusion}

We have shown that existing video motion transfer methods suffer from a fundamental representation shortcut: by deriving driving signals from raw apparent motion or end-to-end video reconstruction objectives, learned encoders conflate subject kinematics with camera ego-motion, actor identity, and dataset domain. To eliminate this entanglement by design, we introduced FreeMotion, a framework that combines geometry-aware flow decomposition with a parameter-free algebraic motion encoding based on Spatial Semantic Pointers. By subtracting camera-induced parallax prior to encoding and binding part-normalized positions with displacements via circular convolution, FreeMotion forms cohesive, invariant action clusters across diverse datasets without a single trainable encoder weight. Coupled with spatially routed LoRAdapters on frozen video generators, FreeMotion achieves state-of-the-art motion fidelity and reconstruction quality while enabling zero-shot cross-subject motion transfer with independent subject and camera control. 

\section*{Acknowledgements} We thank Chris Eliasmith for great discussions.

{
    \small
    \bibliographystyle{ieeenat_fullname}
    \bibliography{main}
}

\clearpage
\setcounter{page}{1}
\maketitlesupplementary
\appendix

\section{Additional UMAP Visualizations}
\label{app:umap}

\begin{figure*}[t]
    \centering
    \includegraphics[width=\textwidth]{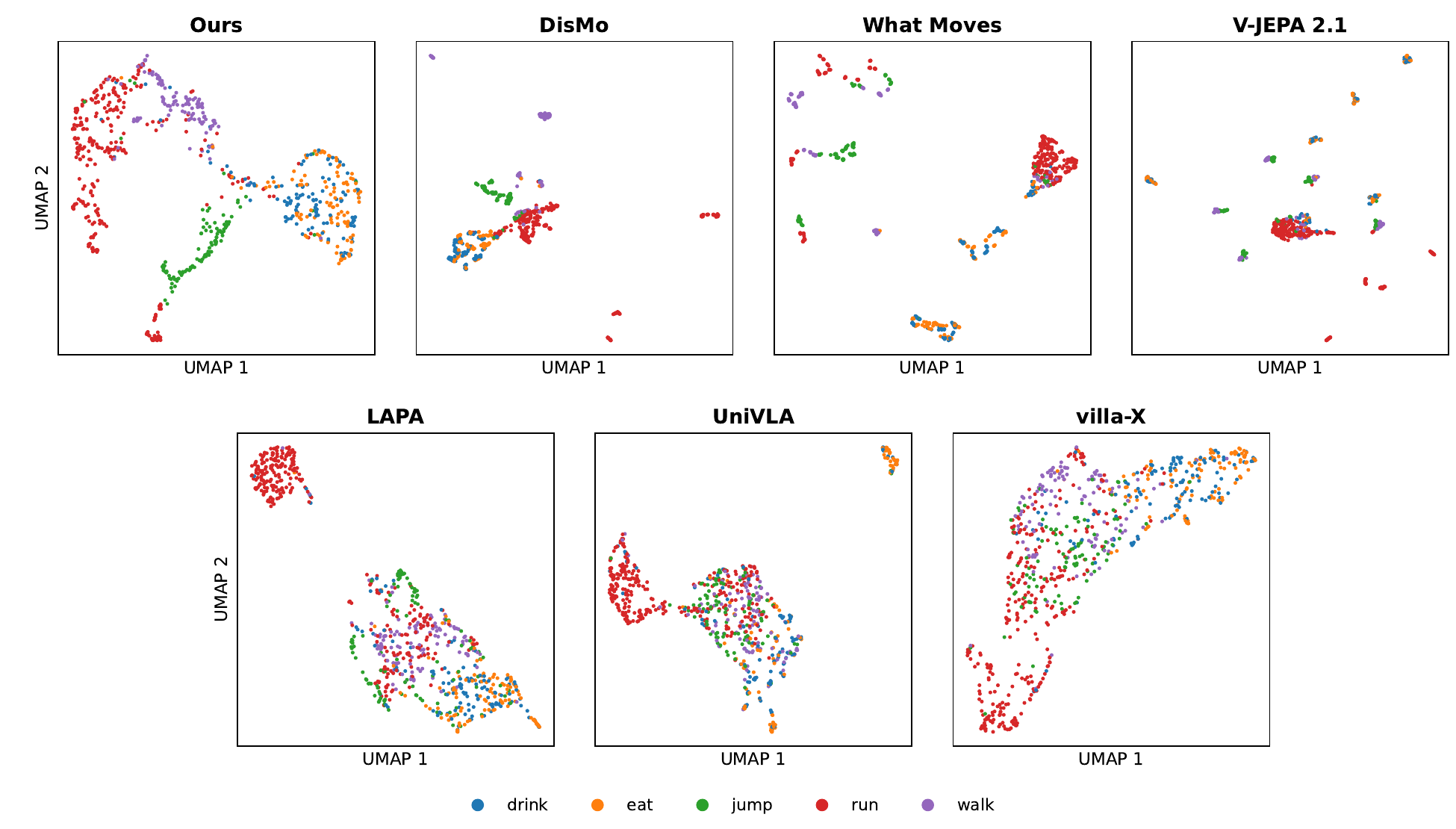}
    \caption{\textbf{Extended action clustering across seven representations (IARD + HMDB-51).} Joint UMAP projections of 500 clips from IARD and 260 in-the-wild movie clips from HMDB-51 across five action classes. FreeMotion (\emph{Ours}) forms cohesive, action-specific clusters across both datasets (overlapping only on kinematically similar upper-body actions \emph{eat} and \emph{drink}) and places related locomotion actions like \emph{walk} and \emph{run} in adjacent clusters. Conversely, video encoders (DisMo~\cite{dismo}, What Moves~\cite{whatmoves}, and V-JEPA~2.1~\cite{vjepa21}) scatter IARD actions into fragmented islands, and latent action models (LAPA~\cite{lapa}, UniVLA~\cite{univla}, and villa-X~\cite{villax}) mix them into an unstructured cloud, while all six collapse nearly all HMDB-51 clips into a single reddish dataset-specific clump.}
    \label{fig:umap_all7}
\end{figure*}

Figure~\ref{fig:umap_all7} provides extended UMAP visualizations across all evaluated baselines. It shows the joint projection of 500 controlled IARD clips~\cite{dismo} and 260 in-the-wild HMDB-51 movie clips for FreeMotion, learned video encoders (DisMo~\cite{dismo}, What Moves~\cite{whatmoves}, and V-JEPA~2.1~\cite{vjepa21}), and latent action models (LAPA~\cite{lapa}, UniVLA~\cite{univla}, and villa-X~\cite{villax}). While FreeMotion merges clips from both datasets into unified action clusters, all six baselines isolate the HMDB-51 clips into a dataset-specific reddish clump while either fracturing IARD actions into disconnected islands (DisMo, What Moves, V-JEPA~2.1) or mixing them into an unstructured cloud (LAPA, UniVLA, villa-X).

All vectors are L2-normalized and projected to two dimensions with UMAP (\texttt{umap-learn} with its default settings: 15 neighbors, minimum distance 0.1, Euclidean metric, and random seed 0). The projection of each method is fitted once on all 760 clips of that method, so IARD and HMDB-51 clips share one embedding.

\section{Stability Under Synthetic Camera Motion}
\label{app:camera_perturbation}

In approximately half of the videos in widely used training datasets~\cite{kinetics700, openvid, sam2}, camera movement displaces a subject's pixels more than the subject's own physical motion does. To quantify how camera ego-motion affects motion representations when the subject's physical action remains unchanged, we evaluate representation stability under synthetic camera perturbations (Table~\ref{tab:camera_perturbation}).

\paragraph{Synthetic pan protocol.}
We evaluate on 84 clips (30 from DAVIS-30~\cite{davis} and 54 randomly sampled from MoveBench~\cite{wanmove}), each 29 frames letterboxed to $512 \times 512$. For each clip, we render a \emph{static} variant (center-cropping a $1/1.2$ window and resizing back) and a \emph{panned} variant (translating the same window horizontally at constant speed by $\approx 3.7$ pixels/frame, or 102.4 pixels total). Every variant is re-processed from scratch by each method. All cosine distances are normalized by $d_{\text{other}}$ (the mean cosine distance between unrelated clips, so $0$ indicates no change and $1$ equals switching clips). We report \emph{Pan shift} ($d(\text{static}, \text{panned})/d_{\text{other}}$), baseline \emph{Re-processing noise} ($d(\text{original}, \text{static})/d_{\text{other}}$, capturing variation from cropping and resampling without camera movement), and the net \emph{Camera effect} (Pan shift minus Re-processing noise, where $0$ indicates complete invariance).

\paragraph{Results.}
As shown in Table~\ref{tab:camera_perturbation}, raw apparent optical flow suffers the largest pan shift (0.514) and a net camera effect of 0.479, confirming that uncompensated trajectories are dominated by observer ego-motion. Learned encoders inherit this vulnerability: DisMo exhibits a net camera effect of 0.368, while What Moves (0.126) and V-JEPA~2.1 (0.077) still show positive camera drift. In contrast, because FreeMotion estimates and subtracts camera-induced flow prior to encoding, it achieves the lowest pan shift (0.100), falling below its baseline re-processing noise (0.174) for a net camera effect of $-0.073$. Similarly, under combined synthetic horizontal pans ($20\%$ frame width) and $1.3\times$ zooms on 910 IARD and 1,000 Jester action clips, FreeMotion retains an average cosine similarity of 0.87 between original and perturbed clips, compared to 0.50 across the learned encoders.

\begin{table}[h]
\centering
\caption{\textbf{Stability under synthetic camera motion.} Normalized representation shift under a synthetic horizontal camera pan alongside baseline re-processing noise on 84 DAVIS-30 and MoveBench clips ($0$ = no shift, $1$ = unrelated clip). Lower values indicate greater stability. FreeMotion achieves the lowest pan shift and eliminates net camera drift.}
\label{tab:camera_perturbation}
\resizebox{\columnwidth}{!}{%
\setlength{\tabcolsep}{4pt}
\begin{tabular}{lccc}
\toprule
Representation & Pan shift $\downarrow$ & Re-proc.\ noise $\downarrow$ & Camera effect $\downarrow$ \\
\midrule
Pixel motion (optical flow) & 0.514 & 0.035 & 0.479 \\
DisMo~\cite{dismo} & 0.424 & 0.055 & 0.368 \\
What Moves~\cite{whatmoves} & 0.229 & 0.103 & 0.126 \\
V-JEPA~2.1~\cite{vjepa21} & 0.188 & 0.111 & 0.077 \\
\midrule
FreeMotion (Ours) & \textbf{0.100} & 0.174 & \textbf{$-$0.073} \\
\bottomrule
\end{tabular}%
}
\end{table}

\section{Impact of Motion Decomposition}
\label{app:ablation}

We ablate the contribution of the three physical motion streams and the semantic region decomposition in Table~\ref{tab:ablation}. Starting from the entity stream alone, we progressively add the camera stream, the background stream, or both, and we compare encoding each entity as a single mask against partitioning it into $N_{\text{reg}} = 12$ DINOv3 semantic regions.

\paragraph{Setup.}
To keep compute tractable, all ablation variants use the LTX-Video-2B backbone and are trained on a fixed 20\% stratified subset of our training corpus (152,848 clips: 103,889 Kinetics-700, 39,732 OpenVid-1M, and 9,227 SA-V). Following DisMo's LTX-Video recipe~\cite{dismo}, each variant is trained with global batch size 64 for 24k updates at learning rate $5 \times 10^{-5}$ (100-step linear warmup, weight decay $10^{-4}$), followed by a 2.4k-update cooldown to zero. Omitted streams are masked during both training and inference; without regions, each entity is encoded as a single mask. We evaluate HMF, MF, and track end-point error (EPE) on MTBench-500~\cite{det} and MoveBench~\cite{wanmove} using 50 sampling steps, seed 0, and text/motion guidance scales of 3.

\paragraph{Camera motion.}
Because the apparent pixel motion of a video combines subject movement with camera ego-motion, conditioning on the entity stream alone leaves the camera trajectory unspecified. Adding the camera stream yields the single largest improvement across both benchmarks, increasing HMF by 7.2\% on MTBench-500 and 8.1\% on MoveBench while reducing MoveBench track error by 25.1\%.

\paragraph{Background motion.}
The background stream captures the residual motion of non-rigid scene elements outside the tracked entity masks, such as flowing water or rustling foliage. Adding the background stream alongside the camera and entity streams further improves motion fidelity on both benchmarks, increasing HMF by an additional 2.1\% on MTBench-500 and 3.6\% on MoveBench.

\paragraph{Entity regions.}
Partitioning each entity into semantic regions describes the independent movement of articulated body parts, such as the limbs of a person, rather than averaging displacements across the entire entity mask. Adding the DINOv3 region decomposition on top of all three streams further boosts HMF and reduces MoveBench track end-point error by 19.8\%.

\begin{table}[h]
\centering
\caption{\textbf{Impact of motion decomposition.} We ablate the camera and background streams and the DINOv3 region decomposition from FreeMotion (LTX-Video-2B, 20\% of the training data). Ent., Cam., and Bg.\ denote the entity, camera, and background streams, and Reg.\ the division of each entity into $N_{\text{reg}}=12$ DINOv3 regions. EPE is the track end-point error in pixels on MoveBench. Both streams improve motion fidelity on both benchmarks, with the camera stream contributing most, and semantic regions further improve motion fidelity and track error on MoveBench.}
\label{tab:ablation}
\small
\setlength{\tabcolsep}{3.5pt}
\begin{tabular}{ccccccccc}
\toprule
\multicolumn{4}{c}{Components} & \multicolumn{2}{c}{MTBench-500} & \multicolumn{3}{c}{MoveBench} \\
\cmidrule(lr){1-4} \cmidrule(lr){5-6} \cmidrule(lr){7-9}
Ent. & Cam. & Bg. & Reg. & HMF $\uparrow$ & MF $\uparrow$ & HMF $\uparrow$ & MF $\uparrow$ & EPE $\downarrow$ \\
\midrule
\checkmark & $\times$ & $\times$ & \checkmark & .806 & .712 & .795 & .629 & 13.41 \\
\checkmark & \checkmark & $\times$ & \checkmark & .864 & .814 & .859 & .724 & \underline{10.04} \\
\checkmark & $\times$ & \checkmark & \checkmark & .822 & .755 & .808 & .672 & 12.65 \\
\checkmark & \checkmark & \checkmark & $\times$ & \underline{.879} & \textbf{.873} & \underline{.876} & \underline{.826} & 11.40 \\
\midrule
\rowcolor{gray!12} \checkmark & \checkmark & \checkmark & \checkmark & \textbf{.882} & \underline{.871} & \textbf{.890} & \textbf{.830} & \textbf{9.14} \\
\bottomrule
\end{tabular}
\end{table}

\section{Additional Implementation Details}
\label{app:implementation}

\paragraph{Semantic region quantization.}
For each tracked entity mask $M_e^t$ from SAM~3~\cite{sam3}, we crop a square window centered on the mask bounding box (longer side enlarged by a 20\% margin on each side) and resize it to $512 \times 512$. We extract DINOv3 ViT-L/16 features~\cite{dinov3} from the 16th transformer block ($32 \times 32$ patches), L2-normalize them, and average over each $3 \times 3$ patch neighborhood. Features are computed on frames $0, 4, \ldots, 24$, and each subject sample reads the nearest such frame shifted by the mask centroid displacement. We project features onto three principal components computed once on 400k mask patches from 3,000 SA-V clips and divide them into $3 \times 2 \times 2$ equal-mass quantile bins ($N_{\text{reg}} = 12$ region types). Subjects with bounding boxes smaller than 24 pixels are discarded.

\paragraph{Camera-induced flow.}
Depth Anything~3~\cite{da3} (\texttt{DA3NESTED-GIANT-LARGE-1.1}) predicts per-frame metric depth $D_t$, intrinsics $K_t, K_{t+1}$, and relative pose $(R_t, \tau_t)$ for every consecutive frame pair. Camera-induced flow $C_t(x)$ at pixel $x$ is computed via rigid 3D reprojection:
\begin{equation}
  C_t(x) = \pi\!\left(K_{t+1}\left(R_t D_t(x) K_t^{-1} \bar{x} + \tau_t\right)\right) - x,
\end{equation}
where $\bar{x}$ denotes homogeneous coordinates and $\pi(\cdot)$ performs perspective division. $C_t$ is set to zero where $D_t \le 0$, stored at stride 4, and bilinearly interpolated. For models with \emph{refined camera flow}, we additionally fit an affine field to the background residual flow $F_t - C_t$ via iteratively reweighted least squares (6 iterations, Huber weights with threshold $1.345 \times \text{MAD}$, weighted by $w_s$) whenever at least 30 background samples exist, adding this correction to $C_t$ and subtracting it from $F_t - C_t$.

\paragraph{Motion samples.}
All samples lie inside the content box of the letterboxed $512 \times 512$ frame. Subject samples are taken on a $r = 4$-pixel grid (kept if $>50\%$ of the $4 \times 4$ cell lies inside $M_e^t$), while background samples are taken at $16 \times 16$ patch centers ($>50\%$ outside all masks) and grouped into an $8 \times 8$ grid. A sample is retained only if its flow lands in the same mask (or background) at $t+1$. Camera samples are taken on an $8 \times 8$ grid and grouped $2 \times 2$ into $4 \times 4$ cells with weight 1. Optical flow is estimated bidirectionally with SEA-RAFT~\cite{searaft}, weighting subject and background samples by forward-backward consistency:
\begin{equation}
  w_s = \exp\!\left(-\frac{\lVert F_t^{\rightarrow}(p_s) + F_t^{\leftarrow}(p_s + F_t^{\rightarrow}(p_s))\rVert^2}{2\sigma^2}\right),
\end{equation}
with $\sigma = 1$ pixel; samples with $w_s < 10^{-3}$ or flow $>256$ pixels are discarded. In Eq.~\eqref{eq:normalization}, we apply scaling constant $c = 50$ (with $a_{e,k,t}$ equal to sample count $\times r^2$). Camera and background coordinates are measured from the content-box corner and scaled by $512 / \sqrt{A_{\text{c}}}$, where $A_{\text{c}}$ is the content-box area.

\paragraph{SSP frequency bank construction.}
The position phase matrix $A \in \mathbb{R}^{D \times 2}$ uses the three unit directions of a regular 2D simplex replicated across $n_s = 32$ linearly spaced scales $k/32$ and $n_r = 32$ rotations over $[0, 2\pi/3)$. The displacement phase matrix $B \in \mathbb{R}^{D \times 2}$ is drawn once with a fixed seed using 3,072 random unit directions and radii uniform in $[0, 1)$, ensuring $A$ and $B$ are independent. Pairing each frequency with its negation and adding a zero-frequency component yields real-valued vectors of dimension $D = 6 n_s n_r + 1 = 6145$. Normalized positions and displacements are divided by length scales $12.5$ and $3.0$, respectively, before phase computation.

\paragraph{Motion tokens, routing, and LoRAdapters.}
Each $6145$-d vector $m_{e,k,t}$ is projected to 1,024 dimensions via a bias-free linear layer and LayerNorm. Vectors for the transitions spanning one latent frame (8 for LTX-Video, 4 for Wan2.2) are concatenated in temporal order and projected back to 1,024 dimensions, summed with learned embeddings for stream type, region/cell index, latent frame, first-frame bounding box, and mean DINOv3 coordinate, and passed through a residual SwiGLU mapping network ($1024 \to 3072 \to 1024$, zero-initialized output) with RMSNorm. Each video patch receives a softmax-weighted mean of overlapping tokens (using a 32-pixel margin around region bounding boxes); uncovered patches and frame 0 receive zero. The resulting $1024$-d patch vector modulates frozen linear layers via rank-64 conditional LoRAdapters~\cite{dismo} placed on all self-attention, cross-attention query/output, and feed-forward projections (224 layers in LTX-Video, 240 in Wan2.2), totaling 134.9M trainable parameters for LTX-Video and 190.2M for Wan2.2.

\paragraph{Training and inference.}
Both LTX-Video-2B~\cite{ltxvideo} ($8\times$ temporal, $32\times$ spatial compression) and Wan2.2-TI2V-5B~\cite{wan2025} ($4\times$ temporal, $16\times$ spatial) train on 25 frames ($16 \times 16$ latent tokens per frame) with the rectified-flow velocity objective ($\epsilon - z_0$). We use AdamW~\cite{adamw} ($\beta_1=0.9$, $\beta_2=0.99$, weight decay 0, grad clip 2, bf16 autocast with fp32 master weights) at lr $10^{-4}$ and global batch size 128 for 60k updates, followed by a 6k-update cooldown to zero. Dropout probabilities are 0.1 for captions, 0.1 per stream, and 0.05 for all motion jointly. At inference, we use the native Euler (LTX-Video) and UniPC (Wan2.2, order 2, shift 5) samplers with 50 steps, seed 0, and dual classifier-free guidance on text and motion ($s_{\text{t}} = s_{\text{m}} = 3$).

\paragraph{Datasets and compute.}
Table~\ref{tab:datasets} summarizes our 764,240-clip training corpus (29-frame native-fps windows letterboxed to $512 \times 512$, using the first 25 frames). Kinetics-700 and OpenVid-1M windows start 10\% into each clip (filtering OpenVid-1M for above-median motion score and discarding clips with no SAM~3 subjects or camera flow $>512$ px). Captions are generated with Qwen3.8-27B for Kinetics-700 and SA-V and embedded with T5 (LTX-Video) and umT5 (Wan2.2). Table~\ref{tab:compute} reports compute across preprocessing, training, ablations, and evaluation.

For DisMo~\cite{dismo} and What Moves~\cite{whatmoves}, we train only the generator conditioning adapters on our corpus using their released pretrained motion extractors (DisMo's extractor was pretrained on 2.8M clips, totaling 4.9k hours).

\begin{table}[h]
\centering
\caption{\textbf{Training data.} Each clip is a 29-frame window at native frame rate, letterboxed to $512 \times 512$.}
\label{tab:datasets}
\small
\setlength{\tabcolsep}{4pt}
\begin{tabular}{llrr}
\toprule
Dataset & Domain & \# Clips & Duration [h] \\
\midrule
Kinetics-700~\cite{kinetics700} & human actions & 519,443 & 165.8 \\
OpenVid-1M~\cite{openvid} & open & 198,662 & 63.8 \\
SA-V~\cite{sam2} & open & 46,135 & 15.5 \\
\midrule
Total & open & 764,240 & 245.1 \\
\bottomrule
\end{tabular}
\end{table}

\begin{table}[h]
\centering
\caption{\textbf{Compute by stage.} Reported in NVIDIA H100 (96GB) GPU-hours (wall time $\times$ GPU count, 8 GPUs per run).}
\label{tab:compute}
\resizebox{\columnwidth}{!}{%
\setlength{\tabcolsep}{4pt}
\begin{tabular}{lr}
\toprule
Stage & GPU-h \\
\midrule
\multicolumn{2}{l}{\emph{Data preprocessing (all 764k clips)}} \\
\quad SAM~3 subject discovery and tracking & 280 \\
\quad Camera-induced flow (Depth Anything~3) & 425 \\
\quad Optical flow (SEA-RAFT) & 80 \\
\quad DINOv3 regions & 50 \\
\midrule
\multicolumn{2}{l}{\emph{FreeMotion training (60k + 6k updates, $512^2$)}} \\
\quad LTX-Video (main + cooldown) & 164.7 \\
\quad Wan2.2 (main + cooldown) & 623.6 \\
\midrule
Ablations (Table~\ref{tab:ablation}, 5 variants) & 197.3 \\
MoveBench evaluation & 34.4 \\
\midrule
\textbf{Total} & \textbf{1,855.0} \\
\bottomrule
\end{tabular}%
}
\end{table}

\section{Additional Qualitative Results}
\label{app:qualitative}

Because motion fidelity, part articulation, and camera stability are \textbf{best viewed in video} rather than static keyframes, we include an interactive HTML viewer (\texttt{index.html}) in the supplementary archive containing 26 synchronized side-by-side video comparisons with playback controls. Each example compares FreeMotion against both feed-forward baselines (DisMo~\cite{dismo}, Motion Prompting~\cite{motionprompting}, What Moves~\cite{whatmoves}, V-JEPA~2.1~\cite{vjepa21}) and optimization-based / zero-shot methods (DMT, MotionDirector, FlowMotion, DiTFlow, HALO) across human actions, articulated subjects, cross-category transfers, and camera-motion scenes.

\begin{figure*}[t]
    \centering
    \includegraphics[width=\textwidth, height=0.85\textheight, keepaspectratio]{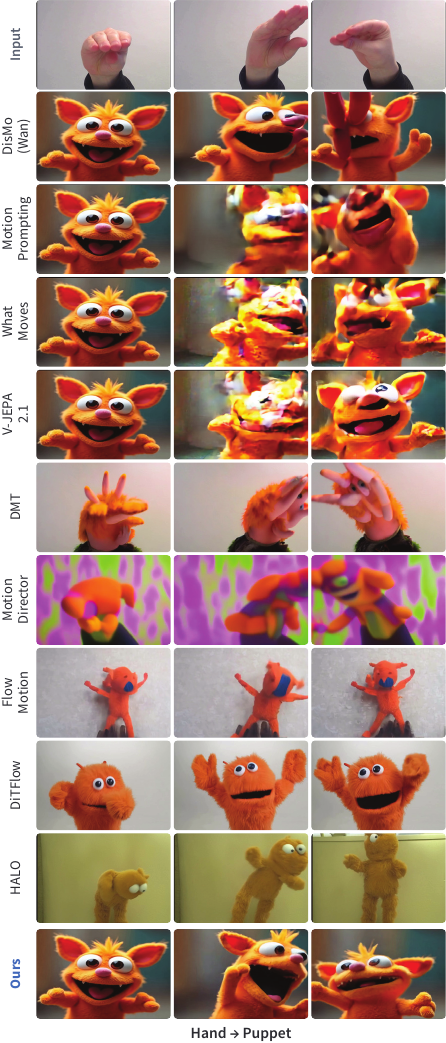}
    \caption{\textbf{Hand $\rightarrow$ Puppet.} FreeMotion translates the opening and closing of the human hand directly into the puppet's mouth articulation. DisMo moves the puppet's head as a rigid whole without opening the mouth, while other baselines either distort the puppet's structure or fail to follow the fine-grained hand kinematics. Best viewed in \texttt{index.html}.}
    \label{fig:qual_app_1}
\end{figure*}

\begin{figure*}[t]
    \centering
    \includegraphics[width=\textwidth, height=0.85\textheight, keepaspectratio]{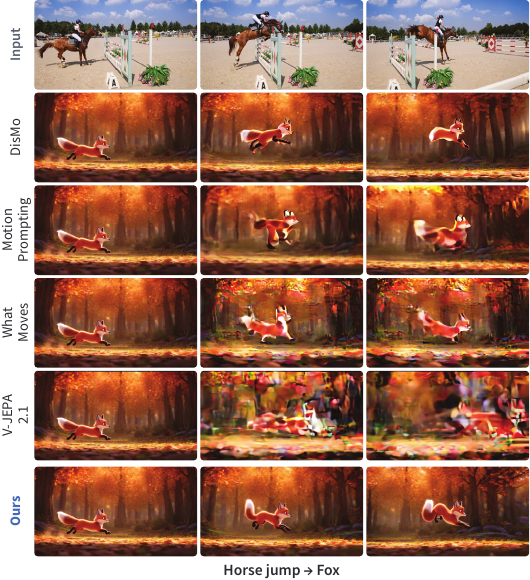}
    \caption{\textbf{Horse jump $\rightarrow$ Fox.} FreeMotion transfers the full airborne jump arc and limb articulation onto the fox while keeping the forest background crisp. DisMo distorts the fox's appearance and cuts off its limbs in the final frame, Motion Prompting heavily blurs the fox mid-jump, What Moves keeps the fox low to the ground while smearing the background, and V-JEPA~2.1 collapses into severe motion artifacts. Best viewed in \texttt{index.html}.}
    \label{fig:qual_app_2}
\end{figure*}

\begin{figure*}[t]
    \centering
    \includegraphics[width=\textwidth, height=0.85\textheight, keepaspectratio]{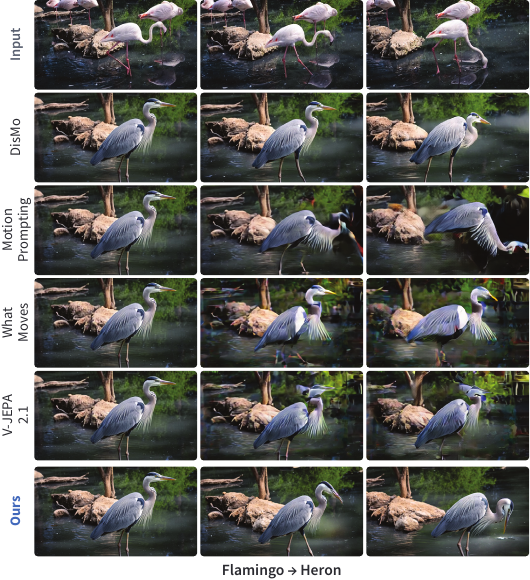}
    \caption{\textbf{Flamingo $\rightarrow$ Heron.} FreeMotion accurately transfers the flamingo's downward neck dip onto the heron while preserving clean anatomy. DisMo and What Moves leave the heron's head mostly upright, V-JEPA~2.1 introduces ghosting around the neck, and Motion Prompting severely distorts the bird's body. Best viewed in \texttt{index.html}.}
    \label{fig:qual_app_3}
\end{figure*}

\begin{figure*}[t]
    \centering
    \includegraphics[width=\textwidth, height=0.85\textheight, keepaspectratio]{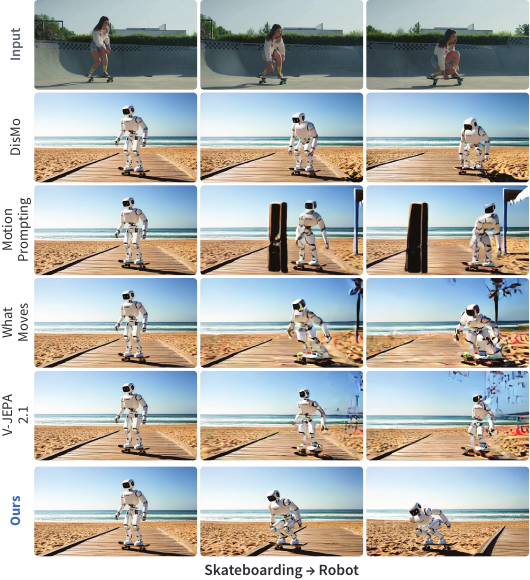}
    \caption{\textbf{Skateboarding $\rightarrow$ Robot.} Despite the reversed stance (the robot faces the opposite direction of the source skateboarder), FreeMotion produces a physically plausible forward trajectory and reproduces the deep crouch with articulated knees and torso while keeping the boardwalk and ocean stable. DisMo and the other baselines move backward and fail to crouch—with Motion Prompting also hallucinating a dark vertical artifact on the boardwalk, and What Moves and V-JEPA~2.1 introducing background distortions on the right. Best viewed in \texttt{index.html}.}
    \label{fig:qual_app_4}
\end{figure*}

\begin{figure*}[t]
    \centering
    \includegraphics[width=\textwidth, height=0.85\textheight, keepaspectratio]{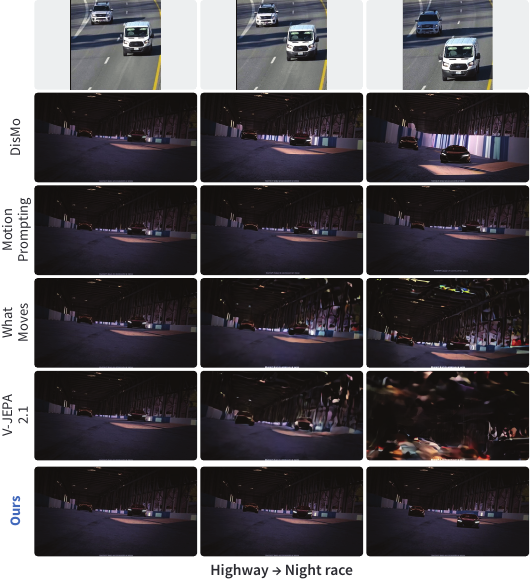}
    \caption{\textbf{Highway $\rightarrow$ Night race.} FreeMotion advances both cars smoothly down the tunnel while keeping the static tunnel structure and lighting fixed. DisMo leaks foreground motion into the scene by shifting the floodlight reflection across the floor and wall, Motion Prompting leaves the cars nearly static, What Moves warps the tunnel walls, and V-JEPA~2.1 collapses by the final frame. Best viewed in \texttt{index.html}.}
    \label{fig:qual_app_5}
\end{figure*}

For convenience, Figures~\ref{fig:qual_app_1}--\ref{fig:qual_app_5} present static keyframe strips for five representative comparisons from the viewer.

\section{LLM Usage Statement}
\label{app:llm_usage}

In this work, we used generative AI tools (Qwen3.8-27B) to generate captions for our training datasets. Additionally, we used generative AI tools, specifically Grammarly, Gemini, and Claude, for sentence restructuring, paraphrasing, identifying relevant literature, and assisting with code and baseline implementations. We did not use generative AI for any experimental analysis. All AI-assisted outputs were thoroughly reviewed by the authors, and all citations were verified against the original publications using Google Scholar. We assume full responsibility for the final content of this work.

\end{document}